\documentclass[letterpaper, 10 pt, conference]{ieee_format/ieeeconf}  

\makeatletter
\centerfigcaptionsfalse
\makeatother

\IEEEoverridecommandlockouts                              
\usepackage[noadjust]{cite}
\usepackage{threeparttable}
\usepackage{url}
\usepackage{xcolor}
\usepackage{kotex}
\usepackage{graphicx}
\usepackage{amsmath,amssymb,amsfonts}

\usepackage{siunitx}
\usepackage{float}
\usepackage{dsfont}
\usepackage{multicol}
\usepackage{bm}
\usepackage{booktabs}
\usepackage{tabularx}
\let\labelindent\relax
\usepackage{enumitem}
\usepackage{diagbox}
\usepackage{multirow}

\usepackage{cuted}
\usepackage{capt-of}
\usepackage[caption=false, font=footnotesize]{subfig}
\usepackage{algorithm}
\usepackage{algpseudocode}
\usepackage{textcomp}
\usepackage{array}
\usepackage{tikz}
\usetikzlibrary{patterns}
\usepackage{circledsteps}
\usepackage{tcolorbox}
\usepackage{colortbl}
\usepackage{xspace}
\tcbuselibrary{breakable, skins}
\usepackage{changepage}
\usepackage{twemojis}
\usepackage[hidelinks]{hyperref}

\newcommand{\midcirc}{\mathbin{\vcenter{\hbox{\scalebox{0.7}{$\bigcirc$}}}}}

\newcommand{\BfPara}[1]{{\noindent\bf#1.}\xspace}
\newcommand{\ItPara}[1]{{\noindent\it#1.}\xspace}

\definecolor{tblBest}{HTML}{9FC5E3}   
\definecolor{tblSecond}{HTML}{C4DBEF}  
\definecolor{tblThird}{HTML}{E2EDF7}   

\def\BibTeX{{\rm B\kern-.05em{\sc i\kern-.025em b}\kern-.08em
    T\kern-.1667em\lower.7ex\hbox{E}\kern-.125emX}}

\title{\LARGE \bf
    DiscoFlow: Disentangled Component Flow Matching with\\Relational Flow Alignment for Bimanual Manipulation
    \vspace{-3mm}
}

\author{Chanyoung Park, Andrew Jeong, Sebin Lee and $\text{Sung-eui Yoon}^\dagger$
\thanks{$^\dagger$Correspondence: \texttt{sungeui@kaist.edu}}
\\
KAIST\vspace{1mm}
\\
\href{https://cosdeneb.github.io/discoflow/}{\texttt{https://cosdeneb.github.io/discoflow/}}
\vspace{-5mm}
}

\begin{document}
    \maketitle
    \thispagestyle{empty}
    \pagestyle{empty}
    \begin{abstract}

While recent generative policies have advanced rapidly to bimanual manipulation with multiple embodiment components, they typically
treat the actions of the robot's separate moving parts as a single entity, predicting them jointly as a monolithic vector.
Such joint prediction can entangle component-specific behavior modes into a shared representation.
To this end, we present DiscoFlow, a flow matching framework that disentangles each component's flow and aligns these flows relationally.
DiscoFlow assigns each articulated component its own source--target pair so that its action remains individually recoverable rather than folded into a shared representation.
It then introduces relational flow alignment, which penalizes disagreement between the component flows during transport, with no additional coordination module or extra training stage.
We conduct extensive experiments on three bimanual manipulation benchmarks spanning diverse embodiments, together with a heterogeneous real-world bimanual platform. DiscoFlow achieves the highest average success rate in every setting, employing 44--122$\times$ fewer parameters than state-of-the-art vision-language-action (VLA) models.

\end{abstract}
    \vspace{-1mm}
    \section{Introduction}
\vspace{-1mm}
Recent visuomotor policies have leveraged the expressive capacity of generative models to predict multimodal action distributions directly from visual observations~\cite{chi2023diffusion, ding2025srfmp, zhang2024flowpolicy}.
Manipulation with a single robotic arm, however, inherently limits the scope of achievable tasks that require both arms at once---such as folding laundry or opening a jar~\cite{rakita2019shared, krebs2022bimanual}.
To address this, bimanual manipulation with multiple embodiment components (\textit{e.g.}, left arm, right arm, head, or mobile base) expands the feasible task space, but introduces a distinct challenge:
each component exhibits its own distinct behavior while coordinating with the other components to accomplish a shared cooperative task.

While existing approaches inject inductive biases into a bimanual policy to promote coordination, such as future state prediction~\cite{xu2025imaginative, chen2025state}, workspace-mediated representations~\cite{grotz2024peract2, liu2025voxactb, wang2025gaudp}, 3D-grounded relative attention over scene and action tokens~\cite{gkanatsios20253dfa}, or dual-codebook embeddings with a shared mapping~\cite{wang2026cubic}, they typically generate the action chunk for every component as a single vector.
Such monolithic generation can entangle component-specific behavior modes by folding the actions of multiple components into a shared representation (refer to Sec.~\ref{sec:3-2}), risking suboptimal or unsafe actions~\cite{dong2025mimicd}.
A different line decomposes the policy into per-component predictions to assign each component its own role~\cite{grannen2023stabilize, jiang2025dif, lu2025anybimanual, im2026twinvla, lee2025interact}.
However, coordination comes from the architecture that relies on additional modules or a multi-stage training pipeline.
Both incur computational cost as each new component demands its own training stage or inference module, which can scale poorly with embodiment complexity.
Coordination is also limited to what the added module can express, rather than being imposed on the generation process.

\begin{figure}
    \centering
    \includegraphics[width=.95\linewidth]{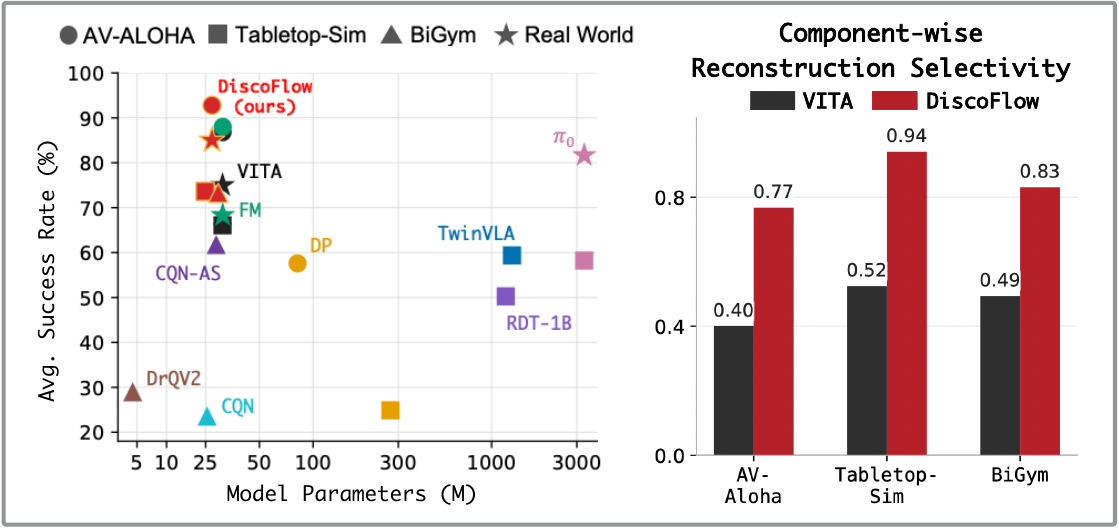}
    \vspace{-2mm}
    \caption{\hspace{-3mm}\textbf{DiscoFlow} performs component-wise disentangled flow matching with relational flow alignment for cooperative bimanual manipulation.
    (Left) Average success rate against model parameters across baselines.
    (Right) Component-wise reconstruction selectivity $\omega_\mathrm{sel}$ ($\uparrow$) against an entangled baseline, showing that each component's action stays individually recoverable rather than blended into a shared representation.}
    \label{fig:overview}
    \vspace{-2mm}
\end{figure}

Motivated by this, we introduce \textbf{DiscoFlow}, a \textit{\textbf{dis}entangled \textbf{co}mponent \textbf{flow} matching framework with relational flow alignment for bimanual manipulation}.
DiscoFlow disentangles each component's source-to-target flow so that its action remains individually recoverable.
It then aligns the relative evolution of these component flows during training, rather than relying on an additional coordination module.
With this end-to-end training in a single stage, DiscoFlow is applicable to diverse embodiments via a flexible component set at low computational cost.

As in Fig.~\ref{fig:overview}, we evaluate the effectiveness of DiscoFlow on three bimanual manipulation benchmarks and a real-world setup, spanning diverse embodiment settings from heterogeneous tabletop arms to whole-body mobile platforms.
DiscoFlow achieves the highest average success rate in every setting while using 44--122$\times$ fewer parameters than large-scale vision-language-action (VLA) models, and achieving the lowest memory usage among recent diffusion- and flow-based policies.
Compared to entangled counterparts, component-level analyses further show stronger component-wise reconstruction selectivity and relationally structured component transports (refer to Secs.~\ref{sec:4-5} and~\ref{sec:4-6}).

\begin{figure*}[t]
    \centering
    \includegraphics[width=.85\linewidth]{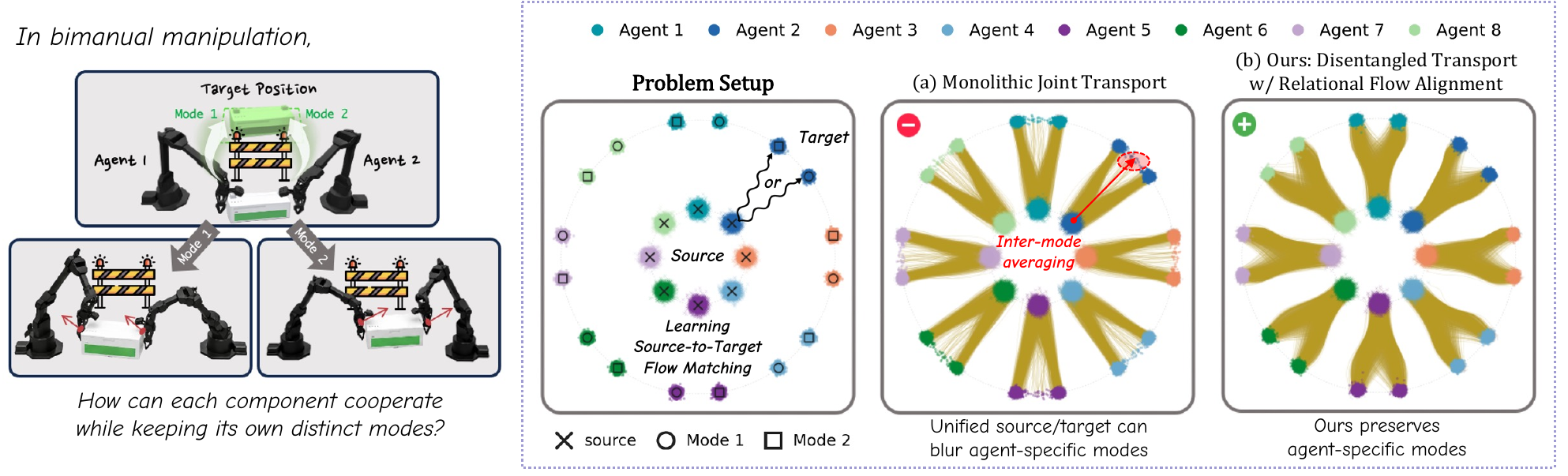}
    \vspace{-3mm}
    \caption{\hspace{-1mm}The \textbf{left} illustrates bimanual manipulation, where multiple articulated components can exhibit distinct component-specific behavior modes within a shared task.
    The \textbf{right} shows a multi-agent transport experiment on Eight-Gaussians, where each agent transports from its own source ($\times$) to multimodal targets ($\midcirc$ or $\Box$). 
    \textbf{(a) Monolithic joint transport} processes all agents through a shared representation and exhibits inter-mode averaging in the agent-specific transports.
    \textbf{(b) DiscoFlow} assigns each agent a separate source--target transport while aligning the relative evolution of the component flows.}
    \vspace{-7mm}
    \label{fig:motivation}
\end{figure*}

In summary, our contributions are as follows:
\begin{itemize}
    \item We propose component-wise disentangled transport that assigns each component its own source--target pair, keeping each component's action individually recoverable instead of folding it into a shared representation.
    \item We introduce relational flow alignment, which aligns how per-component flows evolve relative to one another without a separate coordination module at inference.
    \item Across diverse bimanual manipulation benchmarks and a real-world heterogeneous bimanual platform, DiscoFlow outperforms state-of-the-art flow matching policies and VLA models while using substantially fewer parameters than VLA baselines and less inference memory than recent flow-based policies.
\end{itemize}
    \section{Related Work}\label{sec:2}
\BfPara{Generative Policies for Robot Manipulation}
Empowered by advances in diffusion- and flow-based generative modeling~\cite{rombach2022latent, lipman2023flow}, recent visuomotor policies have adapted these paradigms to robot action generation, enabling expressive multimodal action prediction~\cite{chi2023diffusion, ding2025srfmp}.
However, their real-time deployment is often bottlenecked by iterative generation from a condition-independent source such as standard Gaussian noise to executable actions.
One line of research introduces consistency-based policies that accelerate iterative generation through an additional distillation stage~\cite{prasad2024consistency} or a self-consistency training objective~\cite{zhang2024flowpolicy}.
Another flow matching approach improves the source-to-target transport itself by learning more informative source distributions~\cite{kim2026csfm} or constructing lower-ambiguity source--target couplings through optimal transport~\cite{pooladian2023multisample, tong2024improving} to yield more efficient flows.
Recent policies instantiate this transport design by replacing random noise with task-relevant sources or by making the generated path directly executable online~\cite{gao2025vita, jia2026a2a, jiang2025streaming}. These designs build the source as one latent from the whole observation, so no part of it is assigned to a particular component of the robot.

While these approaches improve the efficiency of the generative transport, they jointly predict every component's action as a single vector.
A single shared representation blurs the components' distinct behavior modes, yielding suboptimal or unsafe actions~\cite{dong2025mimicd}.

\BfPara{Coordination in Bimanual Manipulation}
This entanglement problem also exists in the paradigm of recent end-to-end bimanual policies, which predict joint action chunks from visual observations and proprioceptive states~\cite{zhao2023aloha, liu2025rdt}.
Several works address this by injecting coordination-oriented inductive biases, such as future-state modeling~\cite{xu2025imaginative, chen2025state}, workspace-mediated representations~\cite{grotz2024peract2, liu2025voxactb, wang2025gaudp}, 3D-grounded relative attention over scene and action tokens~\cite{gkanatsios20253dfa}, or dual-codebook embeddings tied through a shared mapping~\cite{wang2026cubic}.
But they still risk obscuring each component's own action, since component-specific action remains coupled to the shared coordination signal.
A different strategy decomposes bimanual behavior through explicit role assignment~\cite{grannen2023stabilize}, selective cross-arm conditioning~\cite{jiang2025dif}, modular composition of pretrained single-arm policies~\cite{lu2025anybimanual, im2026twinvla}, or hierarchical attention with synchronization blocks~\cite{lee2025interact}.
Yet all of these obtain coordination from architecture, at the cost of an additional module at inference or a multi-stage training pipeline for per-arm policies.

Taking this further, DiscoFlow performs disentangled component flow matching by assigning each component its own source--target pair, keeping its action individually recoverable.
It then introduces relational flow alignment, which adds a pairwise term on the component flow velocities.
    \section{Method}\label{sec:method}

\begin{figure*}[t]
    \centering
    \includegraphics[width=.85\linewidth]{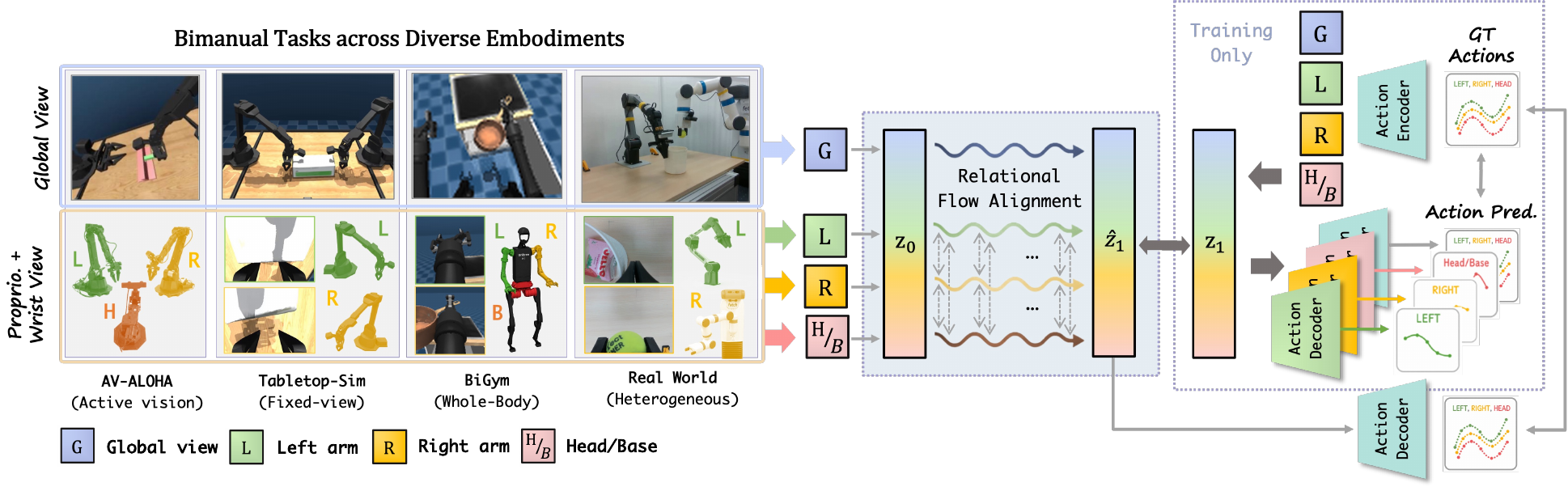}
    \vspace{-3mm}
    \caption{\hspace{-1mm}\textbf{DiscoFlow} designs the source latent $\mathbf{z}_0$ component-wise: each component token encodes only its own proprioceptive state and view, while a separate global token encodes the global view. Ground-truth actions are encoded into a target latent $\mathbf{z}_1$ via the action encoder, following the same tokenization. DiscoFlow then transports $\mathbf{z}_0$ directly to the flow-predicted latent $\hat{\mathbf{z}}_1$ in a conditioning-free manner with relational velocity alignment. Both $\mathbf{z}_1$ and $\hat{\mathbf{z}}_1$ are decoded into action predictions via a shared decoder, while each component's $\mathbf{z}_1$ is also decoded through a private decoder so that its own action remains recoverable. This design allows DiscoFlow to be applied to diverse bimanual embodiments via a flexible component set.}
    \label{fig:method}
    \vspace{-6mm}
\end{figure*}

\subsection{Flow Matching Policy}\label{sec:3-1}

At each timestep $t$, a flow matching policy models the distribution $p(\mathbf{A}_t | \mathbf{o}_t, \mathbf{s}_t)$ over action chunks $\mathbf{A}_t = [\mathbf{a}_t, \ldots, \mathbf{a}_{t+H-1}] \in \mathbb{R}^{H \times d_a}$, where $H$ is the prediction horizon\footnote{$d_*$ denotes the dimensionality of the corresponding vector space.}. The inputs $\mathbf{o}_t$ and $\mathbf{s}_t$ are the visual observations and proprioceptive states.
To model $p(\mathbf{A}_t \!\mid\! \mathbf{o}_t, \mathbf{s}_t)$, the policy transports a source distribution $p_0$ to a target distribution $p_1$ along a continuous path defined by an ordinary differential equation (ODE) $\frac{d\mathbf{x}_\tau}{d\tau} = v_\theta(\mathbf{x}_\tau, \tau \!\mid\! \mathbf{o}_t, \mathbf{s}_t)$~\cite{lipman2023flow}.
Given the linear interpolation $\mathbf{x}_\tau = (1-\tau)\mathbf{x}_0 + \tau\mathbf{x}_1$ between $\mathbf{x}_0 \sim p_0$ and $\mathbf{x}_1 \sim p_1$, the velocity field $v_\theta$ is learned to match the ground-truth velocity $\mathbf{u}_\tau = \mathbf{x}_1 - \mathbf{x}_0$ by minimizing:

\vspace{-2mm}
\begin{equation}
    \mathcal{L}_{\mathrm{FM}}
    = \mathbb{E}_{\tau \sim \mathcal{U}[0,1],\, \mathbf{x}_0,\, \mathbf{x}_1}
    \Bigl[
    \bigl\| v_\theta(\mathbf{x}_\tau, \tau \mid \mathbf{o}_t, \mathbf{s}_t)
    - \mathbf{u}_\tau \bigr\|^2
    \Bigr].
    \label{eq:1}
\end{equation}

At inference, the action chunk is generated by solving the ODE with the learned vector field
$v_\theta$, updating $\mathbf{x}_\tau$ via $\xi$ discretized Euler steps of size $\Delta\tau = 1/\xi$
as $\mathbf{x}_{\tau+\Delta\tau} = \mathbf{x}_\tau + \Delta\tau \cdot v_\theta(\mathbf{x}_\tau, \tau \!\mid\! \mathbf{o}_t, \mathbf{s}_t)$.

For bimanual manipulation, the action chunk comprises $C$ component-wise actions $\mathbf{A}_t = [\mathbf{A}_t^1, \ldots, \mathbf{A}_t^C]$ with $\mathbf{A}_t^c \in \mathbb{R}^{H\times d_c}$.
The observations and proprioceptive states are likewise given per component, together with a shared global view $\mathbf{o}_t^G$ that we include to capture task context common to all components:
$\mathbf{o}_t = [\mathbf{o}_t^1, \ldots, \mathbf{o}_t^C, \mathbf{o}_t^G]$ and $\mathbf{s}_t = [\mathbf{s}_t^1, \ldots, \mathbf{s}_t^C]$, where $\mathbf{o}_t^c$ and $\mathbf{s}_t^c$ are component $c$'s own view and proprioceptive state, with $\mathbf{o}_t^c, \mathbf{o}_t^G \in \mathbb{R}^{d_o}$ and $\mathbf{s}_t^c \in \mathbb{R}^{d_s}$.

\subsection{DiscoFlow Overview}\label{sec:3-2}

As shown in Fig.~\ref{fig:motivation} (left), the components of bimanual platforms can exhibit distinct component-specific behavior modes within a shared task.
However, existing flow matching policies generate the entire action chunk as a single monolithic vector, where a single shared representation must resolve all components' choices at once.
Such a representation cannot hold conflicting component behaviors, so it can blend them into an action not clearly corresponding to any one of them.

To illustrate this effect, Fig.~\ref{fig:motivation} (right) provides a multi-agent transport experiment on Eight-Gaussians, where each agent corresponds to a robot component and transports from its own source to multimodal targets. In this controlled setting, monolithic joint transport in Fig.~\ref{fig:motivation}(a) exhibits inter-mode averaging in the agent-specific transports, producing trajectories that do not correspond to a distinct target mode. We count a sample as mode-averaged when it falls outside an envelope containing all targets, which occurs for $5.05\%$ of the generated samples.
Motivated by this, DiscoFlow introduces \textit{i) Component-wise Disentangled Transport} and \textit{ii) Relational Flow Alignment}.

\BfPara{Component-wise Disentangled Transport}
DiscoFlow disentangles not only the component transport paths but also their source--target endpoints. Each source latent token is constructed from the corresponding component's observation and proprioceptive state, while each target latent token is supervised so that the corresponding action remains individually recoverable. A separate global token encodes the global view to provide shared task context, and the flow network applies joint attention across all tokens during transport.

\BfPara{Relational Flow Alignment}
With component-wise transport, each component has its own flow. However, the objective considers each flow in isolation, rather than how components move relative to each other.
This relation is the difference between their flow velocities, which sets how their relative configuration changes.
We therefore introduce relational flow alignment, which matches the predicted flow velocity difference of each component pair to its target.

DiscoFlow maintains agent-specific transports toward distinct target modes, as shown in Fig.~\ref{fig:motivation}(b), reducing the mode-averaging rate from $5.05\%$ to $0.18\%$.

\subsection{Learning Disentangled Component Flows}\label{sec:3-3}

DiscoFlow trains its component-wise disentangled flows through a total objective $\mathcal{L}_{\mathrm{total}}$ that promotes component-specific action recoverability while aligning the relative evolution of component flows.
To this end, DiscoFlow adopts an action encoder-decoder pair that encodes each component's low-dimensional action chunk into a latent space matched to its high-dimensional visual source, enabling direct source-to-target flow matching~\cite{gao2025vita}.
Beyond this dimensional requirement, operating in a latent action space yields smoother and more reliable action generation than transporting directly in the raw action space~\cite{zhong2025freqpolicy, cola2026flow}.

\BfPara{Direct-Path Flow Matching Loss}
Disentanglement must begin at the source: if the observation is collapsed into a single latent, no downstream objective can assign a direction of transport to a particular component.
As in Fig.~\ref{fig:method}, DiscoFlow therefore factorizes the source itself over components as $\mathbf{z}_0 = [\mathbf{z}_0^1, \dots, \mathbf{z}_0^C, \mathbf{z}_0^G]$, where each token $\mathbf{z}_0^c$ encodes component $c$'s own observation $\mathbf{o}_t^c$ and proprioceptive state $\mathbf{s}_t^c$, while a separate global token $\mathbf{z}_0^G$ encodes the shared global view $\mathbf{o}_t^G$.
The target latent $\mathbf{z}_1=E(\mathbf{A}_t)$, encoded from the ground-truth action by the action encoder $E$, follows the same tokenization $\mathbf{z}_1 = [\mathbf{z}_1^1, \dots, \mathbf{z}_1^C, \mathbf{z}_1^G]$.
DiscoFlow then directly transports $\mathbf{z}_0$ to the flow-predicted latent $\hat{\mathbf{z}}_1$ by solving the flow ODE with $v_\theta$, without explicit conditioning.
$\mathcal{L}_{\mathrm{DFM}}$ learns this transport by matching the predicted velocity to the ground-truth velocity $\mathbf{u}_\tau = \mathbf{z}_1 - \mathbf{z}_0$:
\begin{equation}
    \mathcal{L}_{\mathrm{DFM}} = \mathbb{E}_{\tau \sim \mathcal{U}[0,1],\, \mathbf{o}_t, \mathbf{s}_t, \mathbf{A}_t}\Big[\big\|v_\theta(\mathbf{z}_\tau, \tau) - \mathbf{u}_\tau\big\|^2\Big],
    \label{eq:dfm-loss}
\end{equation}
where $\mathbf{z}_\tau = (1-\tau)\mathbf{z}_0 + \tau\mathbf{z}_1$.
This conditioning-free design reduces inference latency and memory overhead compared to conventional conditioning mechanisms~\cite{gao2025vita}, such as AdaLN~\cite{peebles2023scalable}, FiLM~\cite{perez2018film}, and cross-attention~\cite{rombach2022latent}.
Constructing $\mathbf{z}_0$ from the current observation rather than sampling makes the source noise-free; stochastic sources degrade performance in high-precision manipulation~\cite{gao2025vita}.

\BfPara{Action Encoder-Decoder Loss}
To train the action encoder-decoder pair, $\mathcal{L}_{\mathrm{AED}}$ supervises the shared decoder $D$ to reconstruct actions from both the encoder-based latent $\mathbf{z}_1$ and $\hat{\mathbf{z}}_1$, while minimizing the discrepancy between them:
\begin{multline}
   \mathcal{L}_{\mathrm{AED}} =
    \mathbb{E}_{\mathbf{o}_t, \mathbf{s}_t, \mathbf{A}_t}\Big[ 
    \lambda_1\big\| D(\mathbf{z}_1) - \mathbf{A}_t \big\|_1 \\ + \lambda_2 \big\| D(\hat{\mathbf{z}}_1) - \mathbf{A}_t \big\|_1
    + \lambda_3\big\| \hat{\mathbf{z}}_1 - \mathbf{z}_1 \big\|^2
    \Big],
    \label{eq:aed-loss}
\end{multline}
where $\lambda_* \in \mathbb{R}_{>0}$ is a weighting factor for the corresponding loss term.
This anchors the flow-predicted latent $\hat{\mathbf{z}}_1$ in the ground-truth action $\mathbf{A}_t$ to prevent latent space collapse~\cite{gao2025vita, jia2026a2a}.
However, joint decoding through $D$ alone does not ensure that each component's action remains recoverable from its corresponding latent token.

\BfPara{Component-Wise Disentanglement Loss}
A latent that can only be decoded correctly alongside the other $C-1$ tokens leaves component $c$'s own fidelity unconstrained.
The joint reconstruction in Eq.~\eqref{eq:aed-loss} cannot enforce such per-component decodability, since an orthogonal remixing of $\mathbf{z}_1$ attains the same reconstruction error while spreading each component's information across tokens.
DiscoFlow forces each $\mathbf{z}_1^c = E(\mathbf{A}_t^c)$ to remain independently decodable to component $c$'s own action from $\mathbf{z}_1^c$ alone, employing a private decoder $D_c$:
\begin{equation}
    \mathcal{L}_{\mathrm{CWD}} = \mathbb{E}_{\mathbf{o}_t, \mathbf{s}_t, \mathbf{A}_t}\Big[\textstyle\sum_{c=1}^{C} \big\| D_c(\mathbf{z}_1^c) - \mathbf{A}_t^c \big\|_1 \Big],
    \label{eq:cwd-loss}
\end{equation}
which provides each component's action-encoded $\mathbf{z}_1^c$ with an explicit signal for component-wise action recoverability.
$\mathcal{L}_{\mathrm{CWD}}$ constrains the encoder, so it is applied to $\mathbf{z}_1 = E(\mathbf{A}_t)$; applying it to $\hat{\mathbf{z}}_1$ would confound the encoder's representation with the flow's prediction error.

\BfPara{Relational Flow Velocity Alignment Loss}
Although $\mathcal{L}_{\mathrm{DFM}}$ penalizes each component's flow residual, it does not separately emphasize disagreement across components.
We therefore introduce relational flow velocity alignment, which penalizes the discrepancy between predicted and target pairwise differences in flow velocities for every component pair $(i,j)$, where $i,j\in\{1,\dots,C\}$ and $i<j$:
\vspace{-1mm}
\begin{multline}
    \mathcal{L}_{\mathrm{RVA}}
    =
    \mathbb{E}_{\tau \sim \mathcal{U}[0,1],\, \mathbf{o}_t, \mathbf{s}_t, \mathbf{A}_t} \\
    \Big[
    \textstyle\sum_{i<j}
    \big\|
    \big(
    v^i_\theta(\mathbf{z}_\tau,\tau)
    -
    v^j_\theta(\mathbf{z}_\tau,\tau)
    \big)
    -
    (\mathbf{u}_\tau^i-\mathbf{u}_\tau^j)
    \big\|^2
    \Big].
    \label{eq:rva-loss}
\end{multline}

\ItPara{Lemma 1}
Let $\mathbf{e}^c_\tau = v^c_\theta(\mathbf{z}_\tau,\tau)-\mathbf{u}^c_\tau$ denote the flow-matching residual of component $c$.
Its mean and mean-free residual are defined as $\bar{\mathbf{e}}_\tau = \frac{1}{C}\sum_{c=1}^{C}\mathbf{e}^c_\tau$ and $\tilde{\mathbf{e}}^c_\tau = \mathbf{e}^c_\tau-\bar{\mathbf{e}}_\tau$, respectively. Then, $ \mathcal{L}_{\mathrm{RVA}} = C\,\mathbb{E}\!\left[\sum_{c=1}^{C} \|\tilde{\mathbf{e}}^c_\tau\|^2\right].$

\ItPara{Proof}
Expanding the pairwise sum gives $\sum_{i<j} \|\mathbf{e}^i_\tau-\mathbf{e}^j_\tau\|^2 = C\sum_{c=1}^{C}\|\mathbf{e}^c_\tau\|^2 - \Big\|\sum_{c=1}^{C}\mathbf{e}^c_\tau\Big\|^2 = C\sum_{c=1}^{C}\|\tilde{\mathbf{e}}^c_\tau\|^2.$  $\hfill\square$

Lemma~1 shows that $\mathcal{L}_{\mathrm{DFM}}+\lambda_{\mathrm{RVA}} \mathcal{L}_{\mathrm{RVA}}$ reweights the flow-matching residual as $\mathbb{E}\big[\,C\|\bar{e}_\tau\|^{2}+(1+C\lambda_{\mathrm{RVA}})\sum_{c} \|\tilde{e}^{c}_\tau\|^{2}\big]$, separating the common mode $\bar{e}_\tau$ from the differential mode $\tilde{e}^{c}_\tau$.
This reweighting leaves the nonparametric minimizer $v^{\star}=\mathbb{E}[u_\tau | z_\tau]$ unchanged, so $\lambda_{\mathrm{RVA}}$ does not add supervision.
Because a single network predicts all component velocities through joint attention, we instead interpret $\lambda_{\mathrm{RVA}}$ as controlling how its finite capacity is divided between the two error modes.
A common-mode error displaces all components equally and preserves their relative configuration, whereas a differential-mode error breaks it, yielding the mode-averaged actions.

\BfPara{Contrastive Loss}
To build a more robust and well-structured latent space, contrastive learning is widely used for robot representation learning~\cite{nair2022r3m,gao2025vita}.
Since $\mathbf{z}_0$ is directly transported to the target $\mathbf{z}_1$ in DiscoFlow, keeping each corresponding pair $(\mathbf{z}_0^{(n)}, \mathbf{z}_1^{(n)})$ distinguishable within a batch can help ensure a correct flow transport.
Therefore, DiscoFlow uses a symmetric contrastive objective over the batch $\mathcal{B}$~\cite{radford2021clip} by pulling each corresponding pair together while pushing apart every non-corresponding pair in the batch:
\begin{multline}
    \mathcal{L}_{\mathrm{CL}} = -\frac{1}{2|\mathcal{B}|}\sum_{n=1}^{|\mathcal{B}|}\Bigg[
    \log\frac{\exp(\mathrm{sim}(\mathbf{z}_0^{(n)}, \mathbf{z}_1^{(n)})/\eta)}{\sum_{m=1}^{|\mathcal{B}|}\exp(\mathrm{sim}(\mathbf{z}_0^{(n)}, \mathbf{z}_1^{(m)})/\eta)}
    \\ 
    + \log\frac{\exp(\mathrm{sim}(\mathbf{z}_1^{(n)}, \mathbf{z}_0^{(n)})/\eta)}{\sum_{m=1}^{|\mathcal{B}|}\exp(\mathrm{sim}(\mathbf{z}_1^{(n)}, \mathbf{z}_0^{(m)})/\eta)}
    \Bigg],
    \label{eq:cl-loss}
\end{multline}
where $\exp(\cdot)$, $\mathrm{sim}(\cdot,\cdot)$, $\eta$, and $|\mathcal{B}|$ denote the exponential function, cosine similarity between L2-normalized latents, a temperature hyperparameter, and the batch size, respectively.

Finally, the total loss $\mathcal{L}_{\mathrm{total}}$ combines all objectives:
\vspace{-1mm}
\begin{multline}
    \mathcal{L}_{\mathrm{total}} =
    \lambda_{\mathrm{DFM}} \, \mathcal{L}_{\mathrm{DFM}} + \lambda_{\mathrm{AED}} \, \mathcal{L}_{\mathrm{AED}} + \lambda_{\mathrm{CWD}} \, \mathcal{L}_{\mathrm{CWD}} \\ + \lambda_{\mathrm{RVA}} \, \mathcal{L}_{\mathrm{RVA}} + \lambda_{\mathrm{CL}} \, \mathcal{L}_{\mathrm{CL}}.
    \label{eq:total-loss}
\end{multline}

\BfPara{Inference}
At every timestep $t$, only the observation-derived source $\mathbf{z}_{0}$ and the shared decoder $D$ are employed. Starting from $\mathbf{z}_{0}$, DiscoFlow solves the flow ODE with $\xi$ discretized Euler steps of size $\Delta\tau = 1/\xi$ as $\mathbf{z}_{\tau+\Delta\tau} = \mathbf{z}_\tau + \Delta\tau \cdot v_\theta(\mathbf{z}_\tau, \tau)$, where every step involves joint attention over the $C$ component tokens and the global token. The resulting $\hat{\mathbf{z}}_1$ is decoded into the action chunk via $\mathbf{A}_t = D(\hat{\mathbf{z}}_1)$ that is executed in the environment.
DiscoFlow therefore produces one prediction per observation; component-wise disentangled transport is what keeps that prediction a coherent per-component action rather than a cross-component compromise.
    \vspace{-1mm}
    \section{Experiments}\label{sec:4}

\vspace{-1mm}
\subsection{Experimental Setup}\label{sec:4-1}

We evaluate DiscoFlow across three bimanual manipulation benchmarks and a real-world setting, covering distinct embodiments, camera configurations, and task distributions: \textit{i)} AV-ALOHA~\cite{chuang2025active} (5 active-vision tasks), \textit{ii)} Tabletop-Sim~\cite{im2026twinvla} (4 fixed-view tabletop tasks with \textit{Easy} and \textit{Hard} settings), \textit{iii)} BiGym~\cite{chernyadev2024bigym} (25 whole-body mobile tasks), and \textit{iv)} real-world tasks on a heterogeneous bimanual platform.
For each setting, the component set is defined by the platform's articulated parts (\textit{e.g.}, arms, head, and base), as illustrated in Fig.~\ref{fig:method}.

\BfPara{Baselines} 
We compare DiscoFlow against a diverse set of state-of-the-art policies spanning three categories: \textit{i)} generative visuomotor policies (VITA~\cite{gao2025vita}, FM~\cite{zhang2024affordance}, DP~\cite{chi2023diffusion}, ACT~\cite{zhao2023aloha}), \textit{ii)} large-scale VLA models (TwinVLA~\cite{im2026twinvla}, RDT-1B~\cite{liu2025rdt}, $\pi_0$~\cite{black2024pi0}), and \textit{iii)} behavior cloning (BC)/reinforcement learning (RL) algorithms (IQL~\cite{kostrikov2021offline}, AWAC~\cite{nair2020awac}, CQN~\cite{seo2024continuous}, CQN-AS~\cite{seo2026coarse}, DrQV2~\cite{yarats2021mastering}). 

We consider two variants of VITA~\cite{gao2025vita}, an entangled-flow baseline that represents all components jointly in a shared latent space: VITA-TF (transformer flow network), which replaces VITA's MLP flow network with a transformer to serve as an architecture-matched baseline; 
and VITA-D (divided transport paths), which gives each component an independent flow path but still forms the source and target latents as a single shared representation.
We also include DiscoFlow-TM, a token-mixing variant that applies self-attention across component tokens when forming both the source and target latents ($\mathbf{z}_0$ and $\mathbf{z}_1$), which isolates whether per-component tokens alone suffice without keeping the endpoints separate.

\begin{table}[t]
\centering
\caption{Experimental Hyperparameters}
\vspace{-2mm}
\scriptsize
\setlength{\tabcolsep}{3.5pt}
\begin{tabular}{lcccc}
\toprule
\textbf{Hyperparameter} & \multicolumn{4}{c}{\textbf{Value}} \\
\midrule
Optimizer
    & \multicolumn{4}{c}{Adam} \\
Learning rate (vision backbone) & \multicolumn{4}{c}{$1\mathrm{e}{-4}$ ($1\mathrm{e}{-5}$) w/ cosine scheduler}\\
\midrule
\textit{Architecture} & \multicolumn{4}{c}{(dim, layers, heads)} \\
Flow network
    & \multicolumn{4}{c}{($512$, $4$, $4$)} \\
Action encoder-decoder
    & \multicolumn{4}{c}{($512$, $2$, $4$)} \\
\midrule
$\lambda_{\mathrm{DFM}}$, $\lambda_{\mathrm{CWD}}$, $\lambda_{\mathrm{RVA}}$, $\lambda_{\mathrm{CL}}$
    & \multicolumn{4}{c}{$1.0$, $0.5$, $1.0$, $1\mathrm{e}{-4}$} \\
$\lambda_{\mathrm{AED}}~(\lambda_1,\lambda_2,\lambda_3)$
    & \multicolumn{4}{c}{$1.0~(0.5, 0.5, 1.0)$} \\
\midrule
& \textbf{AV-ALOHA} & \textbf{Tabletop} & \textbf{BiGym} & \textbf{Real} \\
Prediction $H$ / execution length
    & $16/8$ & $20/20$ & $16/16$ & $20/20$ \\
Component-wise token dimension
    & $128$ & $128$ & $96$ & $128$ \\
ODE steps $\xi$
    & $6$ & $10$ & $6$ & $10$ \\
Training steps
    & $25$K & $100$K & $25$--$100$K & $20$K \\
Warm-up steps
    & $500$ & $5$K & $5$K & $1$K \\
Batch size
    & $128$ & $8$ & $8$ & $32$ \\
\bottomrule
\end{tabular}
\label{tab:hyperparams}
\end{table}
\begin{figure}[t]
    \centering
    \includegraphics[width=.9\linewidth]{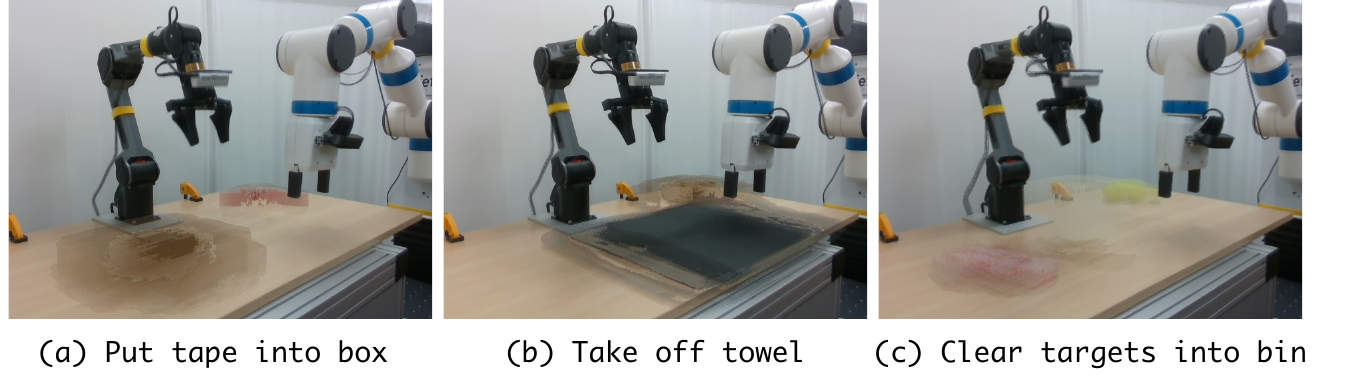}
    \vspace{-3mm}
    \caption{Initial distribution of the real-world tasks.}
    \label{fig:initial_distribution}
    \vspace{-3mm}
\end{figure}

\begin{figure}[t]
    \centering
    \includegraphics[width=.95\linewidth]{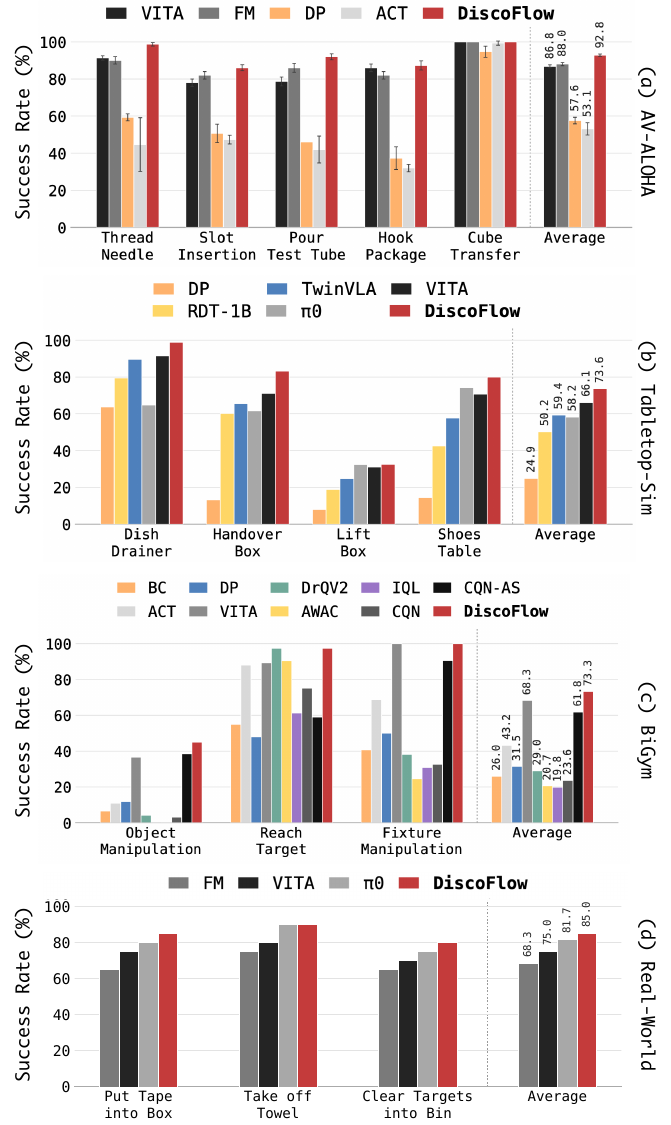}
    \vspace{-3mm}
    \caption{\hspace{-2mm}\textbf{Success rate comparison across benchmarks and the real world.}
    We compare DiscoFlow against a diverse set of baselines: (a) generative visuomotor policies, (b) VLA models, and (c) BC/RL algorithms.
    Error bars in (a) denote one standard deviation over three random seeds.
    Results in (b) are averaged over the \textit{Easy} and \textit{Hard} settings of Tabletop-Sim.
    }
    \label{fig:success-rate}
    \vspace{-2mm}
\end{figure}
\begin{figure}[!h]
    \centering
    \includegraphics[width=.9\linewidth]{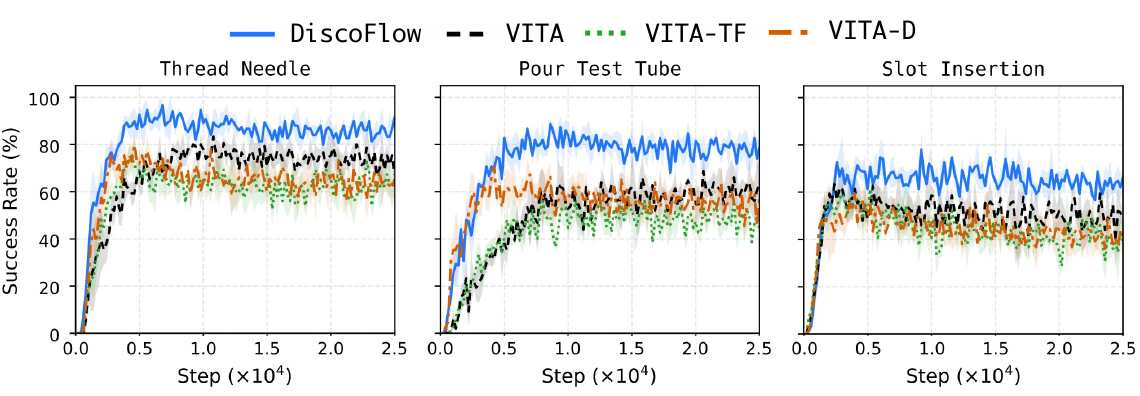}
    \vspace{-3mm}
    \caption{\hspace{-2mm}\textbf{Training convergence.} Online success rate over training steps on three AV-ALOHA tasks. We evaluate each policy every $200$ steps during training with $50$ rollouts. Curves show the mean over three random seeds and shaded regions denote one standard deviation.}
    \label{fig:convergence}
    \vspace{-2mm}
\end{figure}

\BfPara{Implementation Details}
DiscoFlow employs optimal transport conditional flow matching (OT-CFM)~\cite{tong2024improving} as the flow matcher.
For visual encoding, we extract features with ResNet-18~\cite{he2016resnet} to construct the source latent $\mathbf{z}_0$.
Detailed training, architecture, and inference configurations are summarized in Table~\ref{tab:hyperparams}, with training steps for simulation following the standard protocol of each benchmark.

For the real-world experiments, we evaluate three tasks---\textit{Put tape into box}, \textit{Take off towel}, and \textit{Clear targets into bin}---on a heterogeneous bimanual platform consisting of a 6-DoF AgileX PIPER arm and a 7-DoF Fetch Mobile Manipulator.
Observations are captured by three RGB cameras at $640\times480$ and 30\,Hz: a global Intel RealSense and two wrist cameras (RealSense on the PIPER, Logitech BRIO on the Fetch). The recorded streams are downsampled to 20\,Hz for training to match the control rate.
Fig.~\ref{fig:initial_distribution} overlays the first frames of the 50 teleoperated demonstrations per task, illustrating the diversity of object positions and orientations in the collected data.
All methods are evaluated over 20 trials per task with randomized object positions and orientations, where each predicted chunk is executed at 20\,Hz.

\vspace{-1.5mm}
\subsection{Success Rate and Training Convergence}\label{sec:4-2}

Fig.~\ref{fig:success-rate} presents success rate comparisons against state-of-the-art policies in each of the four settings.
DiscoFlow consistently achieves the highest average success rate in every setting, reaching 92.8\% on AV-ALOHA, 73.6\% on Tabletop-Sim, 73.3\% on BiGym, and 85.0\% on heterogeneous real-world tasks.
These comparisons demonstrate that DiscoFlow is applicable across diverse embodiments and task distributions, extending from simulation to real-world bimanual manipulation.
This flexibility comes from the component-wise design itself: adapting to a new platform only requires redefining the component set, since each component contributes its own source and target token.

We also track online success rates during training on \textit{Thread Needle}, \textit{Pour Test Tube}, and \textit{Slot Insertion} from AV-ALOHA, as shown in Fig.~\ref{fig:convergence}.
DiscoFlow's success rate rises the fastest and remains the highest throughout training on all three tasks.
Notably, DiscoFlow already reaches $92.7\%$ and $82.7\%$ at $5$K steps on \textit{Thread Needle} and \textit{Pour Test Tube}, respectively, exceeding the peak success rate achieved by any baseline during training.
Moreover, baseline success rates tend to decline after an early peak rather than converge, most notably on \textit{Slot Insertion}.
This is consistent with the entangled transport in Fig.~\ref{fig:motivation}: a shared representation resolves conflicting component behaviors by blending them, so further optimization settles into such blended actions.

VITA-TF stays below the MLP counterpart on all three tasks, suggesting that DiscoFlow's gains stem from its disentangled flow transport rather than from the transformer backbone.
VITA-D also stays below DiscoFlow on all three tasks, indicating that DiscoFlow's gains cannot be attributed solely to separating the component transport paths.

\begin{table}[t]
    \caption{Efficiency comparison in \textit{AV-ALOHA} ($\downarrow$).}
    \vspace{-2mm}
    \centering
    \scriptsize
    \renewcommand{\arraystretch}{1.12}
    \begin{tabular}{lccccc}
        \toprule
        \multirow{2}{*}{\textbf{Model}} &
        \multirow{2}{*}{\textbf{Architecture}} &
        \multirow{2}{*}{\textbf{Condition}} &
        \multirow{2}{*}{\textbf{Params}} &
        \textbf{Latency} &
        \textbf{Memory} \\
        & & & &
        \textbf{(ms)} &
        \textbf{(MiB)} \\
        \midrule
        \textbf{DiscoFlow} & Transformer & N/A &
        \cellcolor{tblBest}\textbf{27.14\,M} &
        0.3190 &
        \cellcolor{tblBest}\textbf{298.20} \\

        VITA & Transformer & N/A &
        31.80\,M &
        \cellcolor{tblSecond}0.2502 &
        \cellcolor{tblThird}377.55 \\

        VITA & MLP & N/A &
        \cellcolor{tblThird}31.09\,M &
        \cellcolor{tblBest}\textbf{0.2215} &
        \cellcolor{tblSecond}333.86 \\

        FM & Transformer & AdaLN &
        31.16\,M &
        0.3307 &
        410.38 \\

        FM & Transformer & Cross-Attn &
        \cellcolor{tblSecond}29.06\,M &
        0.5102 &
        529.16 \\

        FM & U-Net & FiLM &
        84.05\,M &
        0.3650 &
        818.79 \\

        FM & MLP & AdaLN &
        32.20\,M &
        \cellcolor{tblThird}0.2831 &
        413.95 \\

        DDPM & U-Net & FiLM &
        81.82\,M &
        2.5985 &
        801.47 \\
        \bottomrule
    \end{tabular}
    \vspace{-2mm}
    \label{tab:policy_efficiency}
\end{table}

\vspace{-1mm}
\subsection{Computational Efficiency}\label{sec:4-3}
\vspace{-1mm}

To compare policy efficiency, we measure the inference cost of DiscoFlow on a single NVIDIA RTX 4090 GPU following the protocol of VITA~\cite{gao2025vita}.
Table~\ref{tab:policy_efficiency} reports parameter count, inference latency, and peak inference memory for recent diffusion- and flow-based policies on AV-ALOHA.

DiscoFlow attains both the fewest parameters (27.14\,M) and the lowest memory usage (298.20\,MiB) among all architectures.
Against FM baselines with the same transformer backbone, DiscoFlow uses 12.9\% fewer parameters and 27.3\% less memory than AdaLN conditioning (31.16\,M, 410.38\,MiB), and 43.6\% less memory than cross-attention conditioning (29.06\,M, 529.16\,MiB).
DiscoFlow runs at 0.3190\,ms per action chunk, faster than all transformer- and U-Net-based conditioned baselines (0.3307--2.5985\,ms).
It also stays within 0.1\,ms of the fastest conditioning-free baseline (MLP-based VITA, 0.2215\,ms); this margin is negligible for real-time control.

Furthermore, despite using 44--122$\times$ fewer parameters than RDT-1B (1.2\,B), TwinVLA (1.3\,B), and $\pi_0$ (3.3\,B) as shown in Fig.~\ref{fig:overview}, DiscoFlow achieves the highest average success rate on Tabletop-Sim. It outperforms the strongest VLA baseline (TwinVLA, 59.4\% success rate) by 14.2\,pp.
Together with the highest success rates across all settings, these results show that DiscoFlow achieves strong computational efficiency without trading off task performance.

\begin{figure}[t]
    \centering
    \includegraphics[width=.95\linewidth]{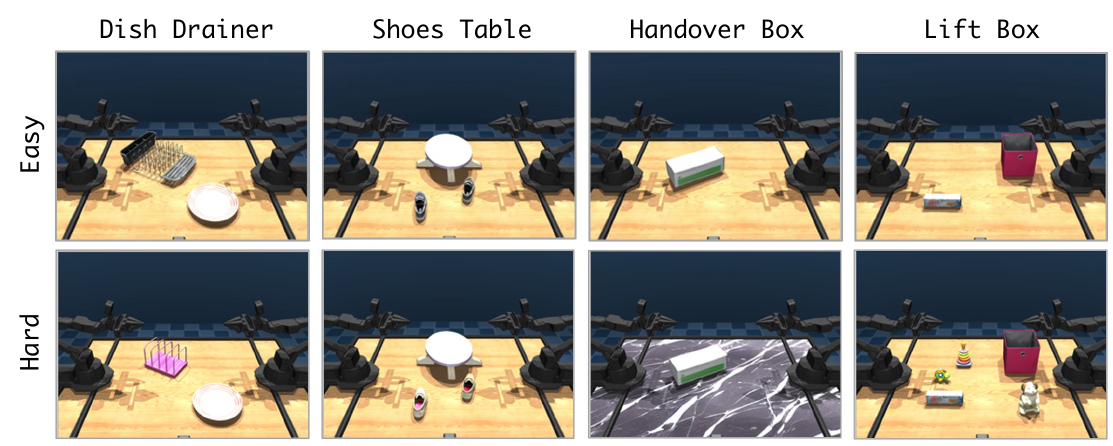}
    \vspace{-2mm}
    \caption{\hspace{-2mm}\textbf{Tabletop-Sim \textit{Hard} setting.} Initial scenes of the four tasks under the \textit{Hard} setting, which varies background textures, object appearance, and placement; policies trained on \textit{Easy} are evaluated on \textit{Hard}.}
    \label{fig:tabletop-ood}
\end{figure}
\begin{figure}[t]
    \centering
    \subfloat[Low-light conditions.]{
        \includegraphics[width=.9\linewidth]{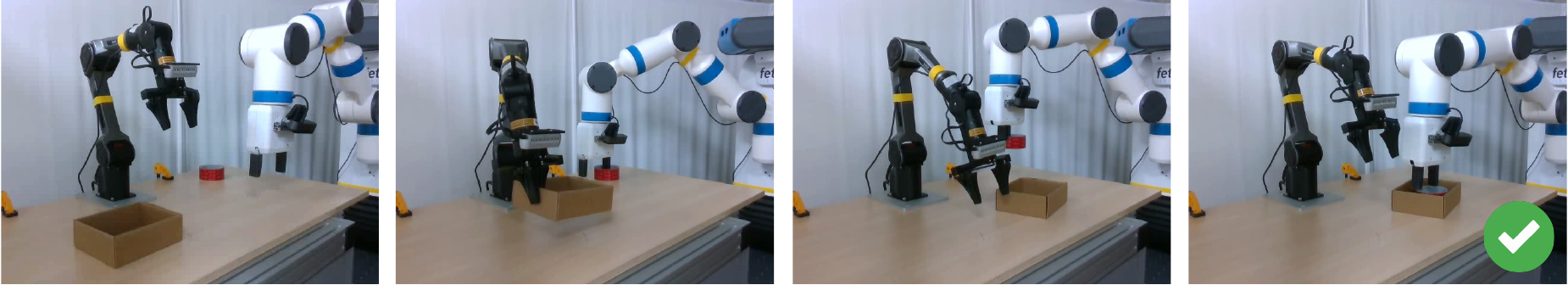}
        \label{fig:ood-light}
    }\\[3pt]
    \subfloat[Color/shape variation.]{
        \includegraphics[width=.9\linewidth]{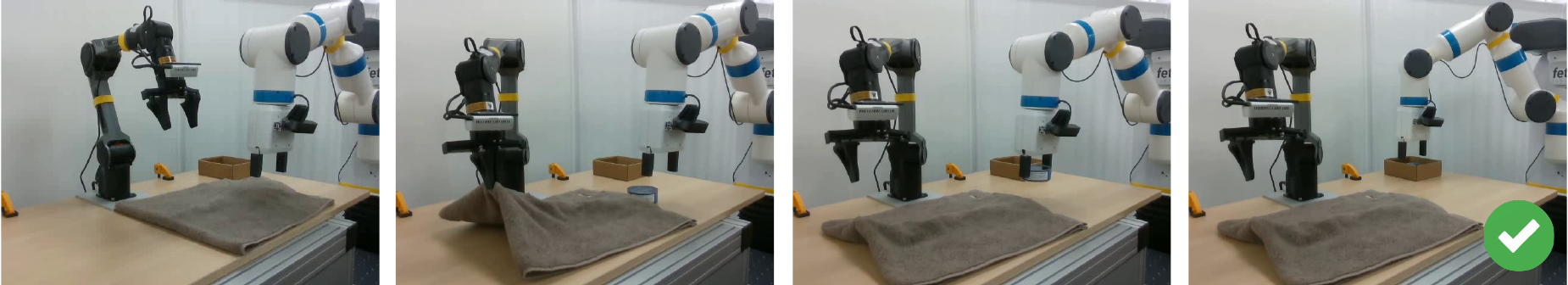}
        \label{fig:ood-color}
    }\\[3pt]
    \subfloat[The presence of visual distractors.]{
        \includegraphics[width=.9\linewidth]{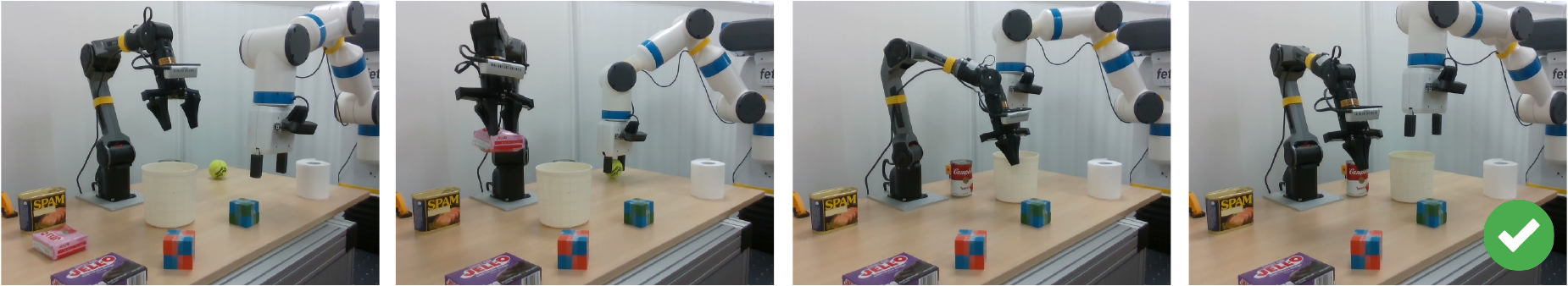}
        \label{fig:ood-distractor}
    }
    \caption{\hspace{-1mm}DiscoFlow under OOD visual conditions.
    In (a), all room lights are turned off, leaving only indirect daylight through the window.
    In (b), the towel color and the shape of the grasped object differ from training.
    }
    \label{fig:ood_experiment}
    \vspace{-2mm}
\end{figure}

\vspace{-1.5mm}
\subsection{Performance under Visual Perturbations}\label{sec:4-4}

We first assess robustness on the \textit{Hard} setting of Tabletop-Sim, where policies trained on \textit{Easy} are evaluated over $500$ rollouts per task under varied background textures, object appearance, and placement as shown in Fig.~\ref{fig:tabletop-ood}. DiscoFlow attains the highest average success rate under these perturbations ($61.1\%$), ahead of VITA ($54.0\%$) and $\pi_0$ ($44.0\%$).

Beyond these simulation comparisons, we further examine DiscoFlow in the real world under three out-of-distribution (OOD) conditions unseen during training: (a) reduced lighting in the scene, (b) changes in the towel color and the grasped object shape, and (c) visual distractors placed in the workspace. Fig.~\ref{fig:ood_experiment} shows how each condition is constructed and that DiscoFlow completes the task in all three cases.

\vspace{-1.5mm}
\subsection{Geometry Analysis of Component-wise Transport}\label{sec:4-5}

\begin{figure}[t]
    \centering
    \includegraphics[width=\linewidth]{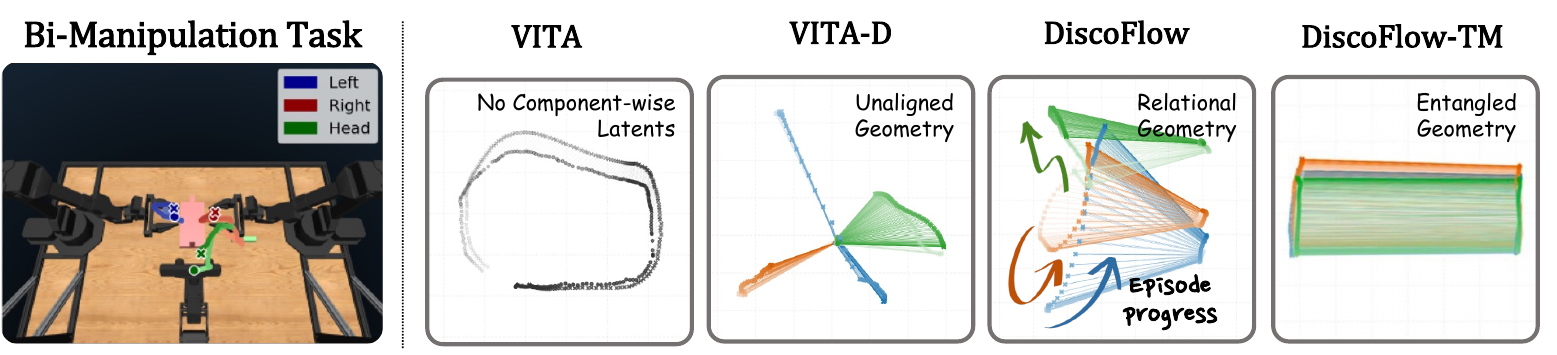}
    \vspace{-7mm}
    \caption{\hspace{-2mm}\textbf{Source and target latents on \textit{Thread Needle}.}
    (Left) Trajectories of the robot's components (left arm, right arm, and head).
    (Right) Source latent $\mathbf{z}_0$ ($\circ$) and target latent $\mathbf{z}_1$ ($\times$) projected to two dimensions by PCA.
    In both, color goes from light to dark as the episode progresses.}
    \label{fig:pca-plot}
\end{figure}

Fig.~\ref{fig:pca-plot} visualizes the source-to-target latent transport, projected to two dimensions by PCA, while Table~\ref{tab:angle-cka} quantifies how the components are arranged relative to one another.
We measure the angle $\theta_{ij}=\arccos\big(|\langle\Delta\mathbf{z}^i,\Delta\mathbf{z}^j\rangle|/(\|\Delta\mathbf{z}^i\|\|\Delta\mathbf{z}^j\|)\big)$ between every pair of component displacements $\Delta\mathbf{z}^c=\mathbf{z}_1^c-\mathbf{z}_0^c$ in each component's own basis.
To assess whether they change together across samples, we also compute linear centered kernel alignment (CKA)~\cite{kornblith2019cka} between the same displacements, which is invariant to rotations of each component's basis. A higher CKA indicates the components change more similarly.

VITA has no per-component tokens, so it does not expose the relation between components for this analysis.
VITA-D's independent component transport diverges to near-orthogonal directions ($85.7^\circ$) with the lowest success rate ($80.5\%$).
DiscoFlow-TM falls back to VITA's level at $86.1\%$, while collapsing the directions to $5.0^\circ$ and raising CKA to $0.812$, even though the component-wise disentanglement loss $\mathcal{L}_{\mathrm{CWD}}$ (Eq.~\ref{eq:cwd-loss}) still supervises each component token to be independently decodable.
This indicates that sharing information across both endpoints eliminates the distinction between components.
DiscoFlow maintains distinct but relationally structured component transports ($48.4^\circ$, CKA $0.611$) with the highest success rate ($92.8\%$).

Qualitatively, Fig.~\ref{fig:pca-plot} shows DiscoFlow capturing how that relation evolves as the episode progresses.
In the \textit{Thread Needle} task, the right and head components first bring the needle to the target hole; only once it is in place does the left component engage to pass the thread through.
DiscoFlow's source-target latent distribution shifts the same way, where brightness encodes episode progress: the right and head components' displacements are large from the start, while the left component's displacement stays negligible and grows only after the right component places the needle.

These results suggest that DiscoFlow's component-wise transports remain distinct while the relation between components evolves with task progress.

\begin{table}[t]
    \caption{Token direction alignment and CKA in \textit{AV-ALOHA}.} \vspace{-2mm}
    \centering
    \scriptsize
    \begin{tabular*}{\linewidth}{l@{\extracolsep{\fill}}ccc}
    \toprule
    Method & Angle & CKA & Success Rate (\%) \\
    \midrule
    VITA               & --                     & --    & \cellcolor{tblSecond}$86.8 \pm 0.8$ \\
    VITA-D             & $85.7^\circ$           & 0.590 & $80.5 \pm 1.1$ \\
    \midrule
    \textbf{DiscoFlow} & $48.4^\circ$           & 0.611 & \cellcolor{tblBest}$\mathbf{92.8 \pm 0.7}$ \\
    DiscoFlow-TM    & $\phantom{0}5.0^\circ$ & 0.812 & \cellcolor{tblThird}$86.1 \pm 1.2$ \\
    \bottomrule
    \end{tabular*}
    \label{tab:angle-cka}
    \vspace{-2mm}
\end{table}

\vspace{-1mm}
\subsection{Component-wise Reconstruction Selectivity}\label{sec:4-6}
\vspace{-1mm}

This section evaluates component-wise reconstruction selectivity by measuring how perturbing one action component affects each reconstructed output component~\cite{suter2019robustly}.
To quantify this, we form $\tilde{\mathbf{A}}_t^{(i)}$ by replacing component $i$'s ground-truth action chunk $\mathbf{A}_t^i$ with $\mathbf{A}_{t'}^i$ sampled at a random timestep $t'$ within the same task.
The induced change in each output component $j$ is measured as $d_{ij} = \mathbb{E}_{t, t'}[\|D(E(\mathbf{A}_t))^j - D(E(\tilde{\mathbf{A}}_t^{(i)}))^j\|_2]$, where the shared decoder $D$ is not trained with component-wise supervision.
These changes are summarized as the component-wise reconstruction selectivity score $\omega_{\mathrm{sel}}$, which subtracts the average off-diagonal entry of $R$ from its average diagonal entry:
$\omega_{\mathrm{sel}} = \frac{1}{C}\sum_i R_{ii} - \frac{1}{C(C-1)}\sum_{i \neq j} R_{ij}$, where $R_{ij} = d_{ij} / \sum_{j'} d_{ij'}$ denotes the normalized response of output component $j$ to perturbing component $i$.
A higher score indicates that perturbing one component changes mainly its own reconstruction, so each latent token selectively carries its own component's action.

\begin{figure}[t]
    \centering
    \includegraphics[width=\linewidth]{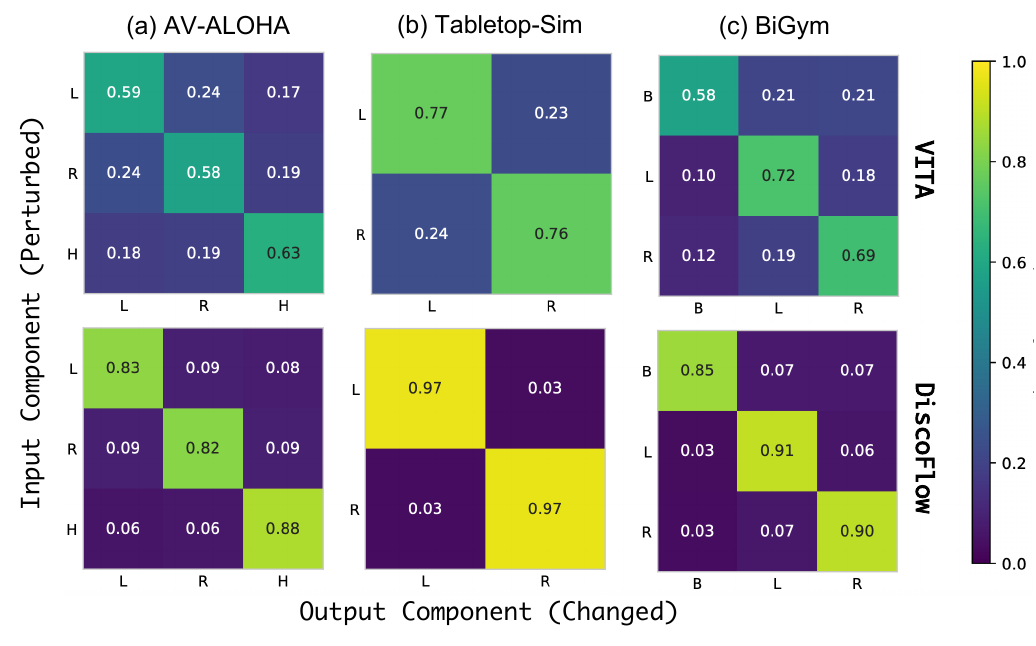}
    \vspace{-8mm}
    \caption{\hspace{-3mm}\textbf{Component-wise reconstruction selectivity.} 
    Entry $(i,j)$ is the normalized response of output component $j$ when component $i$'s action is shuffled across samples.
    A sharper diagonal indicates stronger component-wise reconstruction selectivity.}
    \label{fig:comp_sel}
    \vspace{-2mm}
\end{figure}
\begin{figure}[t]
    \centering
    \includegraphics[width=.95\linewidth]{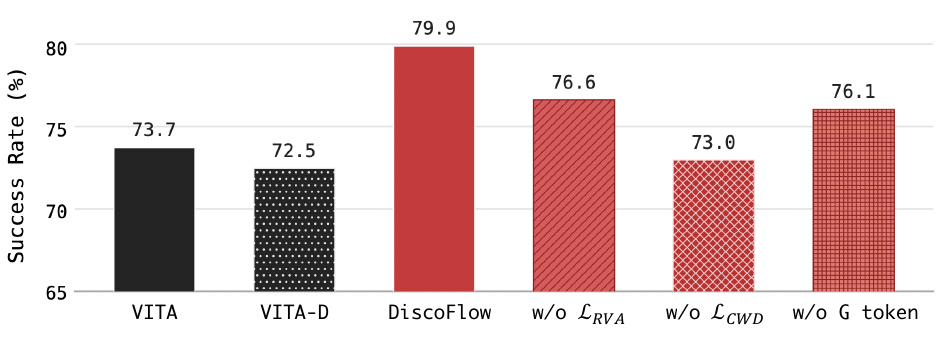}
    \vspace{-3mm}
    \caption{\hspace{-2mm}\textbf{Ablation studies.} To isolate the contribution of each factor, we report success rate for VITA-D and DiscoFlow without relational velocity alignment $\mathcal{L}_{\text{RVA}}$, component-wise disentanglement $\mathcal{L}_{\text{CWD}}$, or the global context token. Success rates are averaged over all simulation benchmarks.}
    \vspace{-2mm}
    \label{fig:ablation-study}
\end{figure}
\begin{figure}[t]
    \centering
    \includegraphics[width=.9\linewidth]{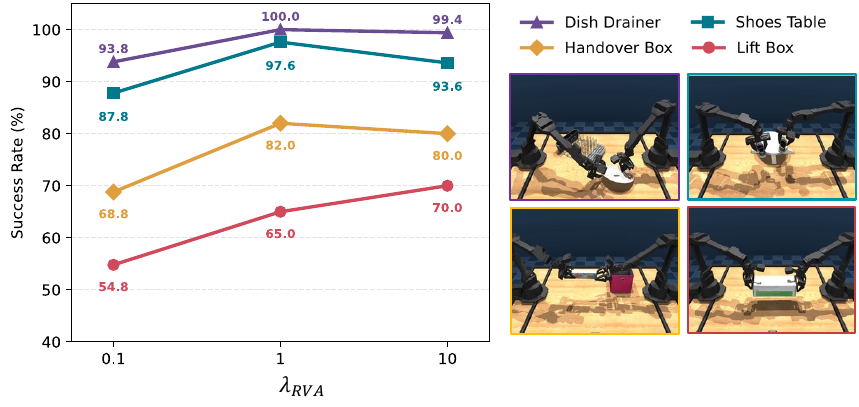}
    \vspace{-3mm}
    \caption{\hspace{-1mm}\textbf{Effect of relational flow alignment.} Success rate across the four Tabletop-Sim \textit{(Easy)} tasks under different weights $\lambda_{\mathrm{RVA}}$.}
    \label{fig:rva_sensitivity}
    \vspace{-2mm}
\end{figure}

As in Fig.~\ref{fig:comp_sel}, DiscoFlow improves component selectivity over VITA by 0.37 on AV-ALOHA (0.77 vs. 0.40), 0.42 on Tabletop-Sim (0.94 vs. 0.52), and 0.34 on BiGym (0.83 vs. 0.49).
This localization is not a direct consequence of $\mathcal{L}_{\mathrm{CWD}}$: DiscoFlow-TM keeps the same loss active yet collapses the component directions (Sec.~\ref{sec:4-5}), indicating that the selectivity comes from the disentangled endpoints.

\vspace{-1mm}
\subsection{Ablation Studies}\label{sec:4-7}
\vspace{-1mm}

Fig.~\ref{fig:ablation-study} evaluates the contribution of each factor in DiscoFlow.
VITA-D slightly underperforms the monolithic VITA baseline (72.5\% vs. 73.7\%), showing that separating the component transport paths alone does not account for DiscoFlow's improvement.
Ablating relational velocity alignment $\mathcal{L}_{\mathrm{RVA}}$ and the global context token drops success rate from 79.9\% to 76.6\% ($-3.3$\,pp) and 76.1\% ($-3.8$\,pp), respectively, indicating that both relational alignment and shared context contribute to performance.
The largest drop comes from removing the component-specific disentanglement $\mathcal{L}_{\mathrm{CWD}}$ (73.0\%, $-6.9$\,pp), which collapses performance back to the level of the VITA baseline.
Without $\mathcal{L}_{\mathrm{CWD}}$, the component tokens are not explicitly supervised for component-wise action recoverability.
 
Together, these results corroborate that DiscoFlow's gains come from the interaction of component-specific disentanglement, relational alignment, and global context.

\vspace{-1mm}
\subsection{Effect of Relational Flow Alignment}\label{sec:4-8}
\vspace{-1mm}

To examine how the strength of relational flow alignment affects policy performance, we vary the weight $\lambda_{\mathrm{RVA}}$ while keeping all other settings fixed.
As shown in Fig.~\ref{fig:rva_sensitivity}, the average success rate across the four Tabletop-Sim (\textit{Easy}) tasks increases from 76.3\% at $\lambda_{\mathrm{RVA}}=0.1$ to 86.2\% at $\lambda_{\mathrm{RVA}}=1$, remaining comparable at 85.8\% with $\lambda_{\mathrm{RVA}}=10$.
By Lemma~1, increasing $\lambda_{\mathrm{RVA}}$ selectively places greater emphasis on the mean-free part of the flow residual (\textit{i.e.}, inter-component disagreement), while the common-mode penalty remains governed by $\mathcal{L}_{\mathrm{DFM}}$.
The improvement from $\lambda_{\mathrm{RVA}}=0.1$ to $1$ therefore suggests that increasing the relative weight on inter-component disagreement provides a useful optimization bias for these bimanual tasks.

Notably, \textit{Lift Box} shows a monotonic improvement, increasing from 54.8\% to 65.0\% and 70.0\% as $\lambda_{\mathrm{RVA}}$ increases from 0.1 to 1 and 10, respectively.
This trend may reflect the tighter relative-configuration requirement of \textit{Lift Box}, where both components must jointly lift and orient the same object.
In contrast, the other three tasks achieve their best performance at $\lambda_{\mathrm{RVA}}=1$ and decline slightly at $10$.
    \section{Conclusion}\label{sec:5}
We introduced DiscoFlow, a disentangled component flow matching framework with relational flow alignment for bimanual manipulation.
DiscoFlow promotes component-wise action recoverability while aligning the relative evolution of component flows during training, without requiring an additional coordination module at inference.
Extensive experiments across three simulation benchmarks and a heterogeneous real-world bimanual platform show that DiscoFlow outperforms state-of-the-art baselines while remaining computationally efficient.
While DiscoFlow achieves strong performance and efficiency, it does not ground its behavior in language instructions; incorporating language conditioning could extend cooperative control to more diverse robotic embodiments, including quadrupedal and humanoid platforms.

    {
        \small
        \bibliographystyle{ieee_format/ieee}
        \bibliography{./ref}
    }
    
\end{document}